# Large Language Models as Short-Answer Markers: Reference Answers, Rater Bias and the Human Agreement Ceiling on Public Benchmarks

K.M.S.S. Kumarasingha[1], M.M.S.M. Hansana[2], W.M.D.M. Wickramasinghe[3], W.B.S. Sameepa[4], R.W.M.S.M. Rasingolla[5], K.M.H.L. Konara[5], W.P.R. Welihinda[6], R.M.D. Jayathilake[7], W.M.C.J.T. Kithulwatta[8], and Kohei Watabe[8]

[1] Department of Information Technology, Sri Lanka Institute of Information Technology, Malabe, Sri Lanka
sajeewakmss@gmail.com

[2] Serviceteam Ltd, Battaramulla, Sri Lanka
senesh.m.hansana@gmail.com

[3] NextgenCodex Pvt Ltd, Galle, Sri Lanka
dilmimwickramasinghe@gmail.com

[4] Department of Information and Communication Technology, Uva Wellassa University of Sri Lanka, Badulla, Sri Lanka
sameepa.wbs@gmail.com

[5] Independent Researcher, Sri Lanka
samitha.mdml@gmail.com, hirukalk@gmail.com

[6] State Key Laboratory of Green Pesticide, Center for Research and Development of Fine Chemicals of Guizhou University, Guiyang 550025, China
iec.welihindage25@gzu.edu.cn

[7] School of Nursing and Midwifery, College of Health and Humanities, University of Derby, Derby, United Kingdom
dilhanjayathilake95@gmail.com

[8] Graduate School of Science and Engineering, Saitama University, Saitama, Japan
chiranthajtk@gmail.com, kwatabe@mail.saitama-u.ac.jp

**Abstract.** Short answers have traditionally been marked manually, which is slow and varies between markers. Large language models (LLMs) are increasingly used to automate this task, yet their agreement with human markers is rarely compared with the agreement between human markers, adjusted for trivial answers or examined for systematic rater effects. Six rater configurations of five LLMs (Claude Opus 5.5, GPT-5.6, Gemini 4 at two thinking levels, Kimi K3 and Llama 4 Maverick) marked 935 substantive answers from two public computer-science short-answer datasets, with and without a reference answer. Agreement was estimated with quadratic weighted kappa (QWK) and cluster bootstrap intervals. With a reference answer, QWK was 0.69–0.82 on Mohler and 0.51–0.82 on SAF; five configurations met the 0.70 criterion on Mohler but only two on SAF. The reference answer raised QWK by 0.09–0.31 for three configurations and had no significant effect on the strongest ones. On Mohler, no configuration agreed with either human rater less closely than the other rater did. Four configurations marked 0.42–0.46 marks below the lecturers on a 5-mark scale, and non-response answers raised SAF agreement by up to 0.29. LLMs are therefore suitable as moderated second markers when a reference answer is supplied, but not as unsupervised replacements for human markers; the results assume no training-data contamination of the public datasets.

# 1 Introduction

Marking constructed responses is one of the most time-consuming duties in university teaching, and the quality of the resulting marks depends on the consistency of human markers [1, 2]. Automated short-answer grading (ASAG) has been studied for more than two decades, but supervised systems require labelled answers for every new question [3–6]. Instruction-tuned large language models (LLMs) remove this requirement, because they can mark an answer from the question alone or from the question and a reference answer [7–9]. Studies of LLMs as evaluators report agreement with humans that approaches inter-human agreement, together with systematic biases such as position and verbosity effects [10, 11].

Reported agreement nevertheless varies widely. GPT-4 reached a kappa of 0.70 against human raters whose mutual kappa was 0.75 on K-12 answers [12], whereas agreement was poor on postgraduate medical answers [13] and reached 0.60 in only 44% of one-shot settings on Finnish course answers [9]. A meta-analysis of 890 results [14] attributes much of this variation to datasets, prompts and reporting practice. A single coefficient does not show whether agreement exceeds human–human agreement, is inflated by trivial answers, accounts for the clustering of answers within questions, or hides systematic severity [15, 16].

These aspects have been studied separately: the reference-answer effect for a single model [7], human-level comparisons against pooled human agreement [12], severity and centrality of LLM raters [17] and degradation for partially correct answers [18]. No identified study has combined, on the same answers, several current LLM configurations under one prompt, paired inference on the reference-answer effect, a rater-substitution comparison with the human ceiling, a supervised baseline, cluster-robust intervals and audits of trivial and degenerate outputs.

Three research questions (RQs) were therefore formulated. **RQ1:** To what extent do LLM markers agree with human markers on substantive computer-science short answers, relative to a supervised baseline and to the agreement between two human raters? **RQ2:** How does the addition of a reference answer change agreement, and how does the change differ between configurations? **RQ3:** Which systematic rater effects characterise LLM marks, and how sensitive are agreement estimates to non-response, corrupted and degenerate outputs? The corresponding research objectives were to estimate agreement with cluster-robust intervals and a rater-substitution analysis (RO1), to test the paired reference-answer effect (RO2), and to characterise severity, proportional bias and score-band errors and the robustness of the estimates (RO3). The contributions of this study are as follows:

1. a paired benchmark of six LLM rater configurations at two guidance levels on 935 public answers (11,219 marks), released with its notebook;
2. cluster-robust estimates showing that the benefit of a reference answer is configuration-dependent;
3. a rater-substitution analysis of the human ceiling that removes the advantage of an averaged gold score;
4. an audit of non-response inflation and degenerate outputs, and a reporting protocol for LLM-marking studies.

The findings show lecturers which errors to expect from LLM second markers, when a reference answer is worth providing and which statistics deployment decisions require.

The remainder of this paper is organised as follows. Section 2 reviews related work, Section 3 describes the methodology, Section 4 reports the results for each research question, Section 5 discusses them, and Section 6 concludes the paper.

# 2 Related Work

Automated marking of short answers has moved from supervised models trained on labelled answers for each question [4–6] to zero-shot marking by LLMs that require only the question and, optionally, a reference answer [7, 9]. Both approaches are validated against human markers, whose own agreement is imperfect and subject to severity and central-tendency effects [1, 2]. Prior work spans four strands: benchmarks and supervised models, LLMs as markers, agreement reporting, and rater effects in LLM scoring.

## 2.1 Short-Answer Grading Benchmarks and Supervised Models

Public ASAG benchmarks include the Mohler collection [4] and the Short Answer Feedback (SAF) dataset [19]. According to the study of Sultan et al. [5], feature-based regressors performed strongly on Mohler. Sung et al. [6] and Filighera et al. [19] reported that fine-tuned transformers improved agreement, at the cost of labelled answers for each target question [3].

## 2.2 Large Language Models as Markers

According to the study of Kortemeyer [7], GPT-4 applied to SemEval-2013 with and without reference answers performed comparably to hand-engineered models. Chamieh et al. [8] found that zero- and few-shot scoring did not yet match fine-tuned systems, Chang and Ginter [9] linked GPT-4 agreement to answer length and prediction spread, and Henkel et al. [12, 20] reported near-human agreement on school-level answers. For essays, Yoshida [21] found that simplified rubrics matched detailed ones for most models, and Harada et al. [22] showed that refined rubrics raised QWK.

### 2.3 Agreement Benchmarks and Reporting Practice

According to the framework of Williamson et al. [15], QWK should reach at least 0.70 and degrade by no more than 0.10 from human–human agreement, although Doewes et al. [16] showed that QWK alone is sensitive to scale and prevalence. Hardy [14] found that human inter-rater agreement did not predict LLM agreement and called for item-level and uncertainty reporting. Zheng et al. [10] and Wang et al. [11] reported human-level agreement for LLM judges together with position effects; Hansana et al. [23] applied similar statistical benchmarking to generative-AI responses, and Sainz et al. [24] and Golchin and Surdeanu [25] showed that contamination of public benchmarks threatens all such comparisons.

### 2.4 Rater Effects in LLM Scoring

According to the study of Xiong et al. [17], LLM centrality was task-dependent. Gurin Schleifer et al. [18] found that agreement degraded for mid-range answers, and Sunkavalli [26] reported severity differences larger than those between trained human raters. These studies address one or two of the aspects combined in this study, and none reports cluster-robust intervals.

## 3 Methodology

A paired within-answer design was adopted: every sampled answer was marked by every configuration under two guidance levels and compared with the human gold score, a supervised baseline and, for Mohler, each of two human raters.

### 3.1 Datasets and Sampling

Two public English datasets were used (Table 1). The Mohler dataset contains 2,273 answers from 31 students in a data-structures course, each scored from 0 to 5 by two raters whose average, in steps of 0.5, is the gold score [4]; the release used lists 81 question identifiers, whereas the original paper reported 80 questions. The English part of SAF contains communication-network answers scored from 0 to 1 in steps of 0.125 [19]; 2,110 answers from its training, unseen-answer and unseen-question splits were pooled. Three anchor answers per question (lowest, median and highest scored) were reserved for future few-shot experiments, and 500 answers per dataset were drawn from the remainder by stratified random sampling with proportional allocation over four normalised score bands (seed 42). Three Mohler entries contained only the spreadsheet error “#NAME?” while carrying human scores of 3–5, and 62 answers were non-response placeholders such as “No response” (1 in Mohler, 61 in SAF). The primary analysis excluded both groups, leaving 496 Mohler answers in 81 questions and 439 SAF answers in 20 questions; results that include them are reported in Section 4.5.

**Table 1.** Descriptive statistics of the evaluation sample. Statistics from the primary-analysis row downwards refer to the primary analysis set.

| Property | Mohler | SAF |
| --- | --- | --- |
| Questions in sample | 81 | 20 |
| Answers sampled / corrupted / non-response | 500 / 3 / 1 | 500 / 0 / 61 |
| Primary analysis answers | 496 | 439 |
| Mean normalised score (SD) | 0.847 (0.203) | 0.828 (0.276) |
| Median length (words) | 16 | 65 |
| Rater 1 vs rater 2 QWK [95% CI] | 0.419 [0.312, 0.531] | Not available |

## 3.2 Prompt and Guidance Levels

All configurations received the same prompt (listed below), which cast the model as an experienced university lecturer, instructed it to focus on subject content, stated the mark range and step, and required a JSON reply containing a score and a one-sentence reason. At guidance level L1, the prompt contained the question and the student answer; at L2, it also contained the instructor’s reference answer. No rubric or marked example was provided.

```
You are an experienced university lecturer marking a short-answer exam
question. Mark the student answer fairly, focusing on the subject content.
Marks: 0 to 5, in steps of 0.5   [SAF: 0 to 1, in steps of 0.125]
Question: <question>
Model answer: <reference answer>   [L2 only]
Student answer: <student answer>
Reply with JSON only, no other text:
{"score": <number>, "reason": "<one short sentence>"}
```

## 3.3 Rater Configurations and Data Collection

Six configurations of five models were evaluated (Table 2). Claude Opus 5.5 and Kimi K3 were used through their consumer chat applications with answers submitted in batches grouped by question, and GPT-5.6 was used through its chat application with one answer per request. Gemini 4 at high and low thinking levels and Llama 4 Maverick were called through application programming interfaces (APIs) with one request per answer, a temperature of 0 and no seed. All submissions were made manually or through the authors’ own API scripts in October 2026; interface settings other than the prompt were left at their defaults. The Claude Opus 5.5 batches contained no human scores. Each configuration marked every answer at both levels, and one Kimi K3 mark was missing. Marks off the valid grid (131, of which 129 came from Kimi K3 on SAF) were rounded to the nearest step. Because access mode differed between configurations, comparisons between configurations were treated as exploratory.

## 3.4 Output-Integrity Screening

Six further Gemini runs (3.1 Pro, 3.5 Flash-Lite and 3.8 Flash at two thinking levels) were collected through the same pipeline as the Gemini 4 runs. Quoted keywords were masked and the distinct rationale templates per run were counted. A run was excluded if (a) it produced fewer than 10 templates or (b) it returned any score outside the scale. These rules were not pre-registered; they were formalised during data inspection, before any agreement was computed. All six runs met rule (a) with 4–8 templates covering 90–100% of marks with five generic quality tiers (for example, “The student answer is comprehensive, accurate, and fully addresses the question” for 1,402 marks), three runs gave identical marks at L1 and L2 for every answer, and Gemini 3.1 Pro (Low) also met rule (b). The root cause could not be established from the logged outputs; a provider-side degradation and a fallback in the collection script are both consistent with the pattern. The retained runs, including both Gemini 4 runs, produced 216–1,825 templates (Table 2).

**Table 2.** Marking runs: access route and request unit, output-integrity screening and L2 agreement (2,000 marks per run; 1,999 for Kimi K3).

| Run | Access, request | Templates | Top-5 share | Out of range | Status (rule) | QWK Mohler | QWK SAF |
| --- | --- | --- | --- | --- | --- | --- | --- |
| Claude Opus 5.5 | Claude app, batch | 923 | 0.35 | 0 | Retained | 0.75 | **0.82** |
| GPT-5.6 | ChatGPT app, single | 1,756 | 0.04 | 0 | Retained | 0.73 | 0.76 |
| Gemini 4 (High) | API, single | 346 | 0.11 | 0 | Retained | 0.79 | 0.69 |
| Gemini 4 (Low) | API, single | 216 | 0.15 | 0 | Retained | **0.82** | 0.65 |
| Kimi K3 | Kimi app, batch | 1,816 | 0.05 | 0 | Retained | 0.73 | 0.51 |
| Llama 4 Maverick | Groq API, single | 1,825 | 0.05 | 0 | Retained | 0.69 | 0.65 |
| Gemini 3.1 Pro (High) | API, single | **5** | 1.00 | 0 | Excl. (a) | 0.17 | 0.10 |
| Gemini 3.1 Pro (Low) | API, single | **4** | 1.00 | **928** | Excl. (a, b) | 0.05 | 0.00 |
| Gemini 3.5 Flash-Lite (High) | API, single | **4** | 1.00 | 0 | Excl. (a) | 0.10 | −0.02 |
| Gemini 3.5 Flash-Lite (Low) | API, single | **8** | 0.94 | 0 | Excl. (a) | 0.08 | 0.02 |
| Gemini 3.8 Flash (High) | API, single | **7** | 0.94 | 0 | Excl. (a) | 0.25 | 0.14 |
| Gemini 3.8 Flash (Low) | API, single | **8** | 0.90 | 0 | Excl. (a) | 0.29 | 0.21 |

Batch: answers submitted in batches grouped by question; single: one answer per request. Templates: distinct rationales after masking quoted keywords. API runs: temperature 0, no seed; chat runs: interface defaults. Bold: values that triggered exclusion and the highest retained QWK.

## 3.5 Feature-Based Supervised Baseline

A feature-based supervised baseline was trained on the non-test answers of each dataset (1,767 Mohler and 1,610 SAF answers to the same questions, including the anchors) and evaluated on the same test answers. Its features were TF-IDF word and character n-grams of the answer, TF-IDF, word-vector and token-overlap similarity to the reference answer, answer length, and the similarity-weighted score of the five most similar training answers to the same question [5]. A ridge regression on all features was the primary baseline, and a gradient-boosting model was also fitted. This setting favours the baseline, which sees labelled answers to the same questions; published fine-tuned transformer results [6, 19] used other splits and metrics.

### 3.6 Statistical Analysis

Agreement with the gold score was measured with quadratic weighted kappa [27] on the full step grid of K categories (11 for Mohler, 9 for SAF):

$$\kappa_w = 1 - \frac{\sum_{i,j} w_{ij} O_{ij}}{\sum_{i,j} w_{ij} E_{ij}}, \; w_{ij} = \frac{(i-j)^2}{(K-1)^2} \tag{1}$$

where O and E are the observed and chance-expected contingency tables. Because answers were nested in questions, all 95% confidence intervals were obtained with a percentile cluster bootstrap that resampled questions with replacement (2,000 replicates) [28]. The paired change $\Delta QWK = QWK_{L2} - QWK_{L1}$ was tested with a paired permutation test that randomly exchanged the L1 and L2 marks of each answer (10,000 permutations) [29], with Holm correction over the 12 configuration–dataset tests [30]. Mean bias (LLM − human) was tested with one-sample Wilcoxon signed-rank tests [31], Holm-corrected over 24 tests. Because bias varied with the score level, regression-based limits of agreement were computed [32]:

$$LoA_m = \hat{d}(m) \pm 1.96 \sqrt{\frac{\pi}{2}} (c_0 + c_1 m) \tag{2}$$

where m is the mean of the two marks, $\hat{d}(m)$ is the fitted difference and $c_0 + c_1 m$ is the fitted absolute residual. Differences from the baseline and between the median ensemble and the best configuration received paired cluster bootstrap intervals. Differences between configurations were explored with Friedman tests on absolute errors, Kendall’s W and Holm-corrected Wilcoxon post hoc tests [33]. The significance level was 0.05, and all analyses were run in Python with SciPy and scikit-learn.

For the human ceiling, the averaged gold score favours the LLMs, because its 0.5-step grid matches LLM marks and averaging removes single-rater noise. Each LLM mark was therefore rounded to the integer scale used by individual raters and substituted for one rater: QWK(LLM, R1) was compared with QWK(R2, R1), and QWK(LLM, R2) with QWK(R1, R2), with paired cluster bootstrap intervals of the differences.

## 4 Results

Question-level cluster intervals were 1.1–1.8 times wider than answer-level intervals, which confirms that answers within a question were not independent.

## 4.1 Agreement with Human Markers (RQ1)

Table 3 and Fig. 1 summarise agreement. At L2, QWK ranged from 0.688 (Llama 4 Maverick) to 0.821 (Gemini 4 Low) on Mohler and from 0.508 (Kimi K3) to 0.820 (Claude Opus 5.5) on SAF. Five of six configurations met the 0.70 criterion on Mohler, whereas only Claude Opus 5.5 and GPT-5.6 met it on SAF. The ridge baseline reached 0.716 [0.651, 0.768] on Mohler and 0.650 [0.581, 0.717] on SAF. In paired comparisons at L2, only the two Gemini configurations on Mohler (up to +0.105) and Claude Opus 5.5 and GPT-5.6 on SAF (up to +0.170) exceeded the baseline with intervals above zero.

**Table 3.** QWK with the gold score and 95% cluster bootstrap CI (primary set: $n = 496$ Mohler, 439 SAF). Bold: highest in each column.

| Configuration | Mohler L1 | Mohler L2 | SAF L1 | SAF L2 |
| --- | --- | --- | --- | --- |
| Claude Opus 5.5 | 0.759 [0.706, 0.805] | 0.755 [0.708, 0.799] | **0.788 [0.671, 0.875]** | **0.820 [0.733, 0.891]** |
| GPT-5.6 | 0.536 [0.388, 0.657] | 0.734 [0.686, 0.780] | 0.448 [0.307, 0.574] | 0.756 [0.671, 0.826] |
| Gemini 4 (High) | 0.776 [0.713, 0.835] | 0.788 [0.722, 0.843] | 0.685 [0.558, 0.784] | 0.692 [0.562, 0.787] |
| Gemini 4 (Low) | **0.815 [0.756, 0.861]** | **0.821 [0.760, 0.870]** | 0.640 [0.482, 0.751] | 0.653 [0.501, 0.766] |
| Kimi K3 | 0.642 [0.555, 0.716] | 0.732 [0.679, 0.784] | 0.527 [0.357, 0.691] | 0.508 [0.352, 0.693] |
| Llama 4 Maverick | 0.422 [0.297, 0.540] | 0.688 [0.628, 0.744] | 0.517 [0.371, 0.645] | 0.649 [0.513, 0.747] |
| Median ensemble | 0.785 [0.734, 0.829] | 0.811 [0.770, 0.849] | 0.734 [0.625, 0.822] | 0.791 [0.701, 0.861] |
| Ridge (feature-based) | 0.716 [0.651, 0.768] | | 0.650 [0.581, 0.717] | |
| Rater 1 vs rater 2 | 0.419 [0.312, 0.531] | | Not available | |

L1: question only; L2: question and reference answer. The baseline and the rater 1 vs rater 2 values do not depend on the guidance level and therefore span L1 and L2; the rater value was computed on the integer scale, and SAF has a single rater.

The two Mohler raters agreed moderately (QWK 0.419 [0.312, 0.531]; Pearson $r = 0.524$; exact agreement 54.2%), close to the 0.586 correlation reported for the full dataset [4]. In the substitution analysis (Table 4), every configuration at L2 agreed with rater 1 more closely than rater 2 did, by 0.287 to 0.442, with all intervals above zero. When rater 1 was replaced, GPT-5.6, Gemini 4 (High) and Gemini 4 (Low) agreed with rater 2 significantly more closely than rater 1 did, and the other three did not differ from rater 1.

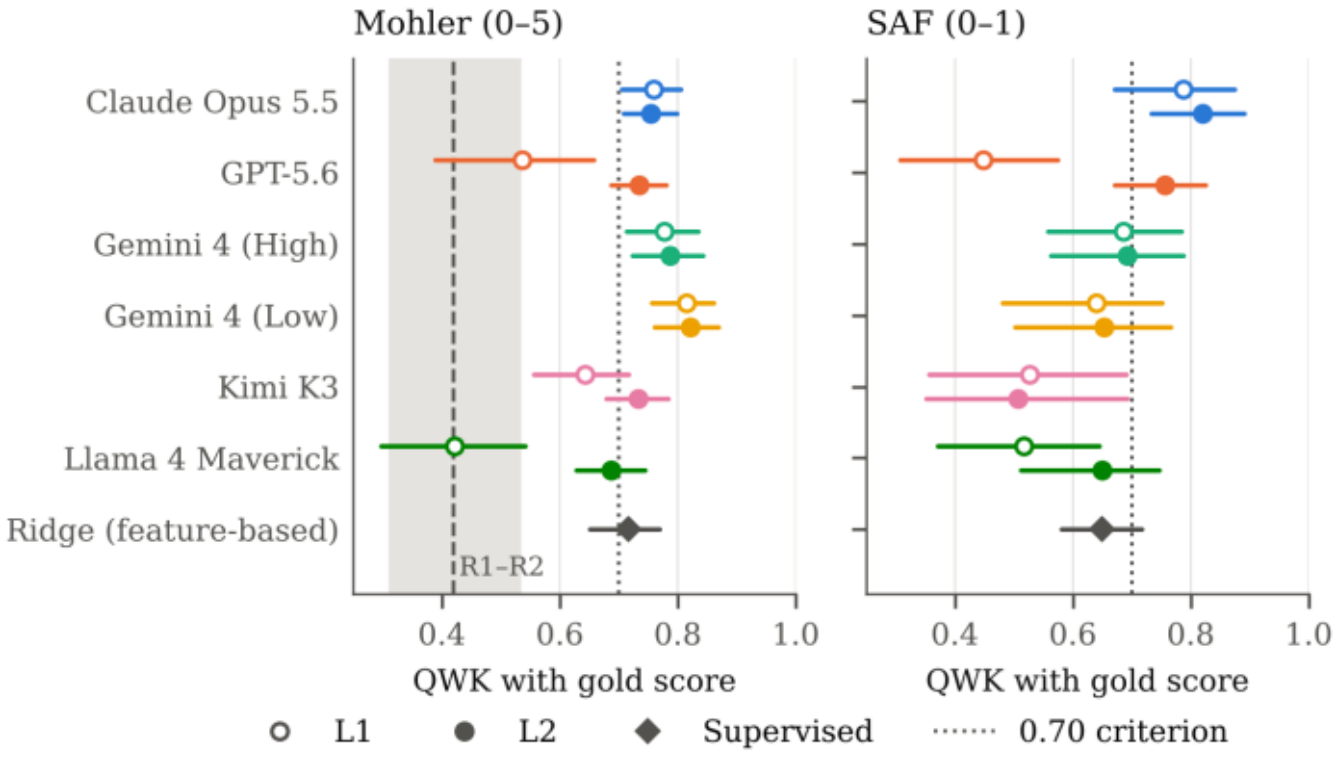

**Fig. 1.** QWK of each configuration with 95% cluster bootstrap intervals (open: L1; filled: L2) and of the feature-based baseline. On Mohler, the shaded band shows the rater 1 vs rater 2 QWK and its interval; SAF has no second rater. The dotted line marks the 0.70 criterion.

**Table 4.** Rater-substitution analysis on Mohler at L2 (integer scale; QWK of rater 1 vs rater 2 = 0.419).

| Configuration | QWK(LLM, R1) | minus QWK(R2, R1) [95% CI] | QWK(LLM, R2) | minus QWK(R1, R2) [95% CI] |
| --- | --- | --- | --- | --- |
| Claude Opus 5.5 | 0.861 | +0.442 [0.336, 0.546] | 0.450 | +0.031 [−0.017, 0.080] |
| GPT-5.6 | 0.809 | +0.390 [0.286, 0.495] | 0.470 | **+0.051 [0.001, 0.105]** |
| Gemini 4 (High) | 0.756 | +0.337 [0.236, 0.435] | 0.502 | **+0.083 [0.022, 0.137]** |
| Gemini 4 (Low) | 0.706 | +0.287 [0.184, 0.390] | 0.553 | **+0.134 [0.057, 0.194]** |
| Kimi K3 | 0.832 | +0.413 [0.302, 0.523] | 0.447 | +0.028 [−0.023, 0.073] |
| Llama 4 Maverick | 0.782 | +0.363 [0.259, 0.473] | 0.391 | −0.028 [−0.084, 0.029] |

Bold: interval excludes zero.

## 4.2 Effect of the Reference Answer (RQ2)

Table 5 reports the paired L2 − L1 changes. The reference answer significantly increased QWK for GPT-5.6 on Mohler (+0.198 [0.092, 0.342]) and SAF (+0.308 [0.187, 0.431]), for Llama 4 Maverick on Mohler (+0.266 [0.159, 0.388]) and SAF (+0.132 [0.046, 0.222]), and for Kimi K3 on Mohler (+0.090 [0.029, 0.161]), and mean absolute error (MAE) decreased in the same cells. No change was significant for Claude Opus 5.5 or either Gemini configuration; the cluster interval for Claude Opus 5.5 on SAF excluded zero (+0.033 [0.008, 0.080]), but the permutation test did not (unadjusted $p = 0.073$).

**Table 5.** Effect of the reference answer (L2 − L1) with 95% cluster bootstrap CI.

| Configuration | ΔQWK [95% CI] | p (Holm) | ΔMAE (marks) | Changed |
| --- | --- | --- | --- | --- |
| **Mohler** | | | | |
| Claude Opus 5.5 | −0.004 [−0.024, 0.020] | 1.000 | +0.026 | 214 |
| GPT-5.6 | **+0.198 [0.092, 0.342]** | **0.001** | −0.217 | 289 |
| Gemini 4 (High) | +0.011 [−0.003, 0.029] | 0.403 | −0.014 | 116 |
| Gemini 4 (Low) | +0.005 [−0.001, 0.013] | 0.403 | −0.006 | 26 |
| Kimi K3 | **+0.090 [0.029, 0.161]** | **0.001** | −0.110 | 304 |
| Llama 4 Maverick | **+0.266 [0.159, 0.388]** | **0.001** | −0.398 | 281 |
| **SAF** | | | | |
| Claude Opus 5.5 | +0.033 [0.008, 0.080] | 0.403 | −0.009 | 46 |
| GPT-5.6 | **+0.308 [0.187, 0.431]** | **0.001** | −0.071 | 261 |
| Gemini 4 (High) | +0.007 [0.000, 0.016] | 0.403 | −0.001 | 5 |
| Gemini 4 (Low) | +0.013 [0.000, 0.029] | 0.108 | −0.002 | 7 |
| Kimi K3 | −0.019 [−0.214, 0.164] | 1.000 | +0.005 | 181 |
| Llama 4 Maverick | **+0.132 [0.046, 0.222]** | **0.002** | −0.019 | 144 |

p: paired permutation test on ΔQWK (10,000 permutations), Holm-corrected over 12 tests; bold: significant at 0.05. Changed: answers whose mark differed between L1 and L2.

## 4.3 Exploratory Comparison of Configurations

Friedman tests on absolute errors were significant in all conditions ($p < 0.001$) with small effects (Kendall’s $W = 0.064–0.146$). At L2, both Gemini configurations had the lowest error on Mohler and Claude Opus 5.5 on SAF (Holm-adjusted $p < 0.001$), while the remaining configurations were largely indistinguishable. Because the SAF leader marked question batches, which allow comparison between answers [34], these rankings cannot be attributed to the models alone. The median ensemble did not exceed the best single configuration at L2 (−0.010 [−0.052, 0.036] on Mohler, −0.030 [−0.058, −0.001] on SAF), even though the best configuration was selected post hoc.

## 4.4 Bias, Proportional Bias and Score Compression (RQ3)

On Mohler, the four non-Gemini configurations were significantly stricter than the lecturers (Table 6): mean bias ranged from −0.850 to −0.357 marks at L1 and from −0.463 to −0.415 at L2, about 9% of the scale. Gemini 4 (High) was unbiased at L2 (−0.064, Holm $p = 0.654$) and Gemini 4 (Low) was slightly lenient (+0.098). On SAF, Claude Opus 5.5 and both Gemini configurations were lenient by +0.050 to +0.098, while GPT-5.6 and Kimi K3 showed no significant bias. Bias depended on the score level: the regression slopes of the difference on the mean were positive on Mohler (+0.11 to +0.42) and negative on SAF (−0.43 to −0.17, Kimi K3 excepted), so that low-scoring answers were marked down on Mohler and up on SAF. The classical 95% limits of agreement on Mohler spanned 2.5–3.6 marks on the 5-mark scale and were widest for low-scoring answers (Fig. 2).

**Table 6.** Bias, exact and adjacent agreement, limits of agreement and proportional bias at L2.

| Configuration | Mean bias [95% CI] | Exact % | Adjacent % | 95% LoA | Slope |
|---|---|---|---|---|---|
| **Mohler (marks 0–5)** | | | | | |
| Claude Opus 5.5 | −0.463*** [−0.565, −0.362] | 44.4 | 67.5 | −2.03, 1.10 | +0.42 |
| GPT-5.6 | −0.415*** [−0.525, −0.311] | 42.3 | 69.0 | −2.08, 1.25 | +0.41 |
| Gemini 4 (High) | −0.064 [−0.144, 0.022] | 55.2 | 78.4 | −1.56, 1.43 | +0.29 |
| Gemini 4 (Low) | +0.098*** [0.033, 0.169] | 54.6 | 79.8 | −1.14, 1.34 | +0.11 |
| Kimi K3 | −0.426*** [−0.524, −0.334] | 44.8 | 67.3 | −2.09, 1.24 | +0.41 |
| Llama 4 Maverick | −0.452*** [−0.570, −0.330] | 38.9 | 65.9 | −2.25, 1.34 | +0.41 |
| **SAF (marks 0–1)** | | | | | |
| Claude Opus 5.5 | +0.050*** [0.028, 0.080] | 70.8 | 79.7 | −0.24, 0.34 | −0.17 |
| GPT-5.6 | +0.011 [−0.021, 0.046] | 45.1 | 81.3 | −0.33, 0.35 | −0.24 |
| Gemini 4 (High) | +0.074*** [0.045, 0.112] | 64.7 | 71.8 | −0.28, 0.43 | −0.29 |
| Gemini 4 (Low) | +0.098*** [0.062, 0.145] | 63.8 | 69.5 | −0.26, 0.45 | −0.40 |
| Kimi K3 | −0.007 [−0.044, 0.034] | 52.2 | 71.3 | −0.54, 0.53 | −0.01 |
| Llama 4 Maverick | −0.019*** [−0.059, 0.027] | 20.3 | 79.7 | −0.41, 0.37 | −0.43 |

Bias = mean (LLM − human). Wilcoxon signed-rank test, Holm-corrected over 24 tests: * $p < 0.05$, ** $p < 0.01$, *** $p < 0.001$. Adjacent: within one step. Slope: regression of the difference on the mean of the two marks.

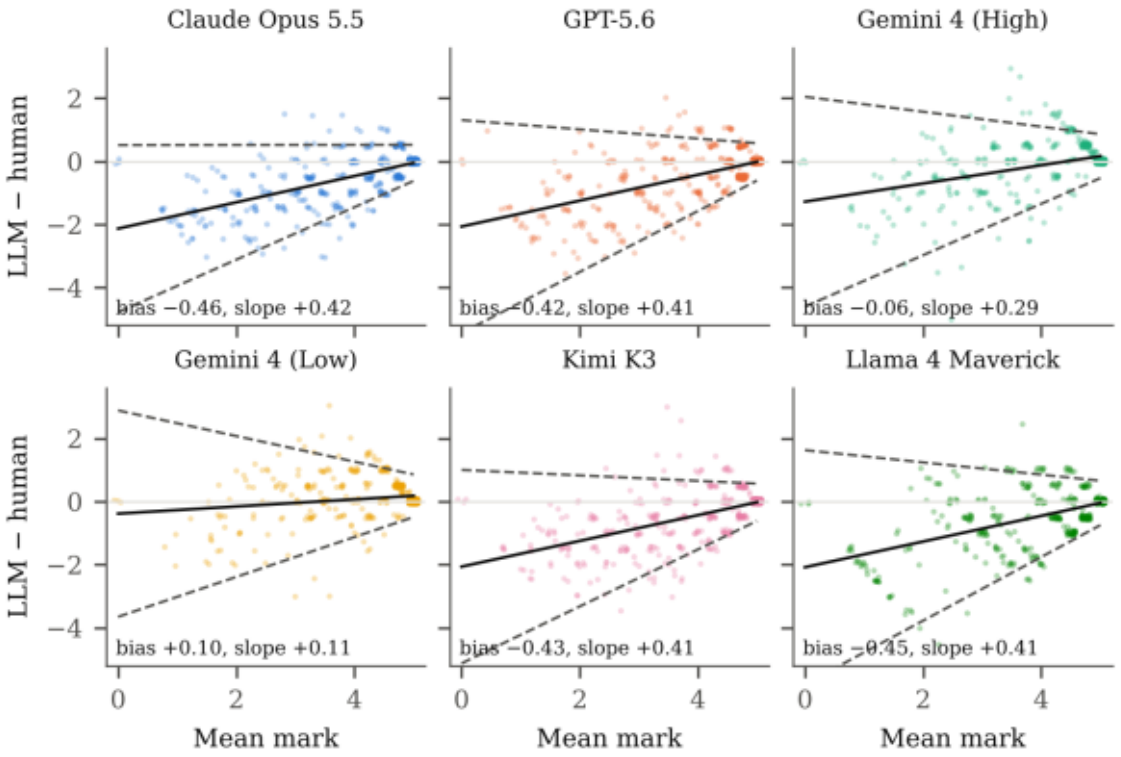

**Fig. 2.** Bland–Altman plots for Mohler at L2 with regression-based bias (solid) and 95% limits of agreement (dashed). Points are jittered; the positive slopes show that disagreement and under-marking concentrate in low-scoring answers.

Errors also differed by answer quality. On SAF at L2, genuinely wrong answers (human score 0, $n = 23$) were over-credited by +0.19 to +0.39 of the scale and partially correct answers in (0, 0.5] by +0.20 to +0.39, whereas full-mark answers were under-credited by −0.12 to −0.01, a central-tendency pattern. On Mohler, partially correct answers were marked −0.24 to +0.01 and full-mark answers −0.06 to −0.01. For Llama 4 Maverick, the reference answer moved the bias on full-mark Mohler answers from −0.211 to −0.058.

### 4.5 Robustness of the Estimates

Including the 61 SAF non-response placeholders raised QWK by 0.10–0.29, for example from 0.820 to 0.923 for Claude Opus 5.5 and from 0.653 to 0.862 for Gemini 4 (Low), because blank answers are trivially scored zero; with them, five of six configurations would have passed 0.70 at L2. Re-including the corrupted Mohler entries lowered QWK by 0.019 to 0.033. Excluding the off-grid Kimi K3 marks changed its SAF QWK from 0.527 to 0.499 at L1 and from 0.508 to 0.509 at L2. The excluded Gemini runs scored below every retained configuration (Table 2), so their exclusion did not alter any conclusion.

## 5 Discussion of Results

Current LLMs approached human agreement on public benchmarks, but their errors were systematic and depended on the score level, which determines how LLM marks should be moderated.

### 5.1 Interpretation of the Findings

With respect to RQ1, agreement was high on Mohler and moderate on SAF once trivial answers were removed. On Mohler, the configurations were at least as close to each human rater as the other rater was, consistent with near-human agreement on K-12 answers [12]. The low ceiling and the closer agreement with rater 1 are, however, equally consistent with a tendency shared by the models and that rater. Because the feature-based baseline matched most configurations, the practical advantage of LLMs lies in requiring no labelled answers rather than in higher agreement, in line with earlier comparisons [7, 8].

For RQ2, the reference answer helped configurations that were weak or severe without guidance and changed few marks of the strongest configurations. For Claude Opus 5.5 it improved ranking but increased strictness, which indicates literal matching against the reference wording; model-specific effects of guidance were also reported for essays [21, 22].

With respect to RQ3, the dominant risk was systematic rather than random. Severity on Mohler and over-credit of weak answers on SAF replicate, on computer-science data, the severity and centrality effects [17, 26] and mid-range degradation [18] reported for LLM raters.

### 5.2 Implications for Practice and Reporting

Lecturers should supply a reference answer, which never reduced agreement significantly and reduced disagreement between configurations; calibrate marks on a moderated set, because an offset of about 0.4 marks affects every student; and double-mark low-scoring and borderline answers, where limits of agreement were widest. Limits of up to 3.6 marks on a 5-mark scale do not support unsupervised summative use. Studies of LLM marking should report (1) agreement without trivial and corrupted answers, (2) cluster-robust intervals, (3) a human ceiling by rater substitution, (4) a supervised baseline, (5) mean and proportional bias with limits of agreement, (6) an output-integrity screen with the excluded runs, and (7) access routes, request units and decoding settings.

### 5.3 Limitations and Threats to Validity

**Internal validity.** Chat-based configurations ran with uncontrolled interface settings and two marked question batches, so the rankings are exploratory. Each condition was run once, so differences below about 0.05 QWK should not be interpreted, and the integrity rules were formalised after inspection, although before any agreement was computed.

**External validity.** Both datasets have been public for years and no memorisation probe was run, so every comparison with the human ceiling is conditional on the absence of contamination [24, 25]. The results concern English computer-science short answers.

**Conclusion validity.** SAF contributed only 20 questions, so its intervals are wide; the Mohler gold score averages two raters with modest agreement, and the baseline was feature-based rather than a fine-tuned transformer.

## 6 Conclusion

This study benchmarked six LLM rater configurations on 935 substantive public computer-science short answers under two guidance levels. For RQ1, QWK with a reference answer was 0.69–0.82 on Mohler and 0.51–0.82 on SAF; five configurations met the 0.70 criterion on Mohler and two on SAF, and on Mohler no configuration agreed with either human rater less closely than the other rater did. For RQ2, the reference answer raised QWK significantly for three configurations and had no significant effect on the strongest ones. For RQ3, four configurations were systematically stricter than lecturers on Mohler, all configurations over-credited weak answers on SAF, and non-response answers inflated agreement by up to 0.29 QWK.

### 6.1 Novelty and Contributions

The novelty lies in the combination of paired marking of the same answers by six current configurations under one prompt, cluster-robust inference, a rater-substitution analysis of the human ceiling, a supervised baseline and integrity audits, which together yield a reporting protocol for LLM-marking studies. Future work will use API access with fixed decoding settings, memorisation probes and unpublished Sri Lankan university examination answers.

**Data, Code and Ethics.** All answers, LLM marks, rationales and the analysis notebook are available at https://doi.org/10.5281/zenodo.24479336 (MIT and CC BY 4.0 licences). Only public, de-identified datasets were used.

**Use of Generative AI.** Generative AI tools was used for grammar correction of the manuscript and for writing the analysis notebook code. The whole content was reviewed and verified by the authors, who take full responsibility for this publication.

**Disclosure of Interests.** The authors have no competing interests to declare that are relevant to the content of this article.